\documentclass[journal,10pt,letterpaper]{IEEEtran}

\usepackage{cite}%
\usepackage{amsmath,amssymb}
\usepackage{graphicx}
\usepackage{booktabs}
\usepackage{xcolor}
\usepackage{pifont}
\usepackage{afterpage}
\usepackage{tikz}
\usetikzlibrary{arrows.meta,calc}
\usepackage[colorlinks,citecolor=green!50!black,linkcolor=blue!60!black,urlcolor=blue!60!black]{hyperref}
\newcommand{\rev}[1]{#1}
\newcommand{\revb}[1]{#1}

\begin{document}

\title{EventReasoner: Event-based Visual Reasoning with Verifiable Rewards}
\author{Yijin Xu,~\IEEEmembership{Member,~IEEE,} Wenhui Li, Yuhao Chen, Hualiang Wei, and Ying Wang,~\IEEEmembership{Member,~IEEE}%
\thanks{The authors are with the College of Computer Science and Technology, Jilin University, Changchun 130012, China (e-mail: \nolinkurl{xuyj21@mails.jlu.edu.cn}; \nolinkurl{liwh@jlu.edu.cn}; \nolinkurl{chenyh17@mails.jlu.edu.cn}; \nolinkurl{weihl23@mails.jlu.edu.cn}; \nolinkurl{wangying_jlu@163.com}). \emph{(Corresponding author: Ying Wang.)}}}

\IEEEaftertitletext{\vspace{-18pt}}
\AddToHookNext{shipout/foreground}{%
  \put(0,-746){\makebox[\paperwidth][c]{%
    \parbox{\textwidth}{\centering\normalfont\footnotesize
      This work has been submitted to the IEEE for possible publication.\\
      Copyright may be transferred without notice, after which this version may no longer be accessible.\par}}}%
}
\maketitle

\begin{abstract}
Event cameras capture visual changes with high temporal resolution and dynamic range, but understanding event observations requires more than recognizing objects or describing scenes. Event-conditioned reasoning raises two challenges: questions must require evidence from the events, and models must learn from the correctness of their own inferences. We present EventReasoner, which addresses them through reasoning-oriented data construction and reinforcement learning with verifiable rewards. We construct EventReasoner-24K, 24,000 questions on N-ImageNet recordings that refer to target objects through contextual, functional, or spatial cues, keep category labels as verifiable answers, and exclude questions answerable by a text-only language model. We then apply group relative policy optimization, which rewards model-generated answers for their correctness, and extend it to counting, direction, and distance tasks on event videos. On the 4,000 validation questions, EventReasoner improves accuracy from 19.10\% after supervised fine-tuning to 32.00\%. Code and data are available at \mbox{\url{https://github.com/GregXu247/EventReasoner}}.
\end{abstract}


\section{Introduction}
\afterpage{%
\begin{figure}[t]
\centering
\includegraphics[width=\columnwidth]{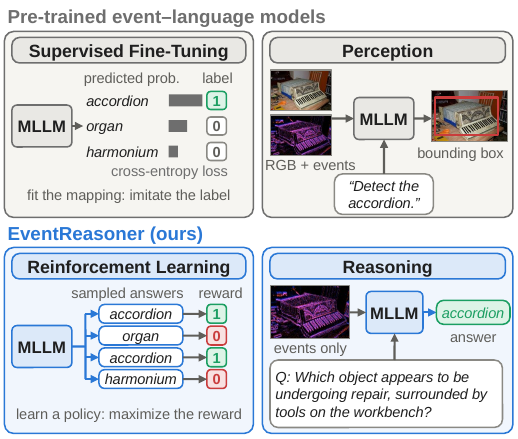}
\caption{\rev{Pre-trained event--language models versus EventReasoner: learning
signal (left) and task (right).}}
\label{fig:teaser}
\end{figure}
\begin{figure*}[t]
\centering
\includegraphics[width=\textwidth]{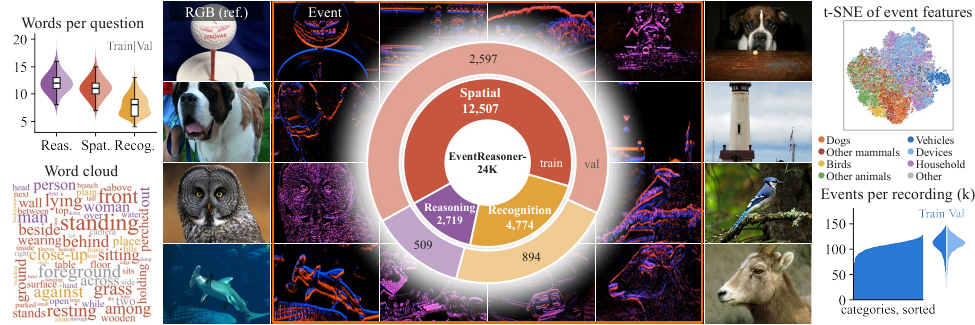}
\caption{\rev{EventReasoner-24K.} \revb{Center: questions per tier in the training set, inner
ring, and in the validation set, outer ring. The framed event images are the
only visual input, and the RGB images are shown for reference.} \rev{Sides: dataset
statistics.}}
\label{fig:data}
\end{figure*}
\afterpage{%
\begin{figure}[!t]
\centering
\includegraphics[width=\columnwidth]{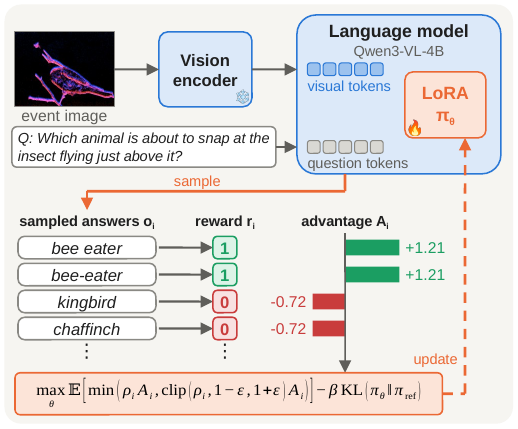}
\caption{\revb{Training process of EventReasoner. The model samples several
answers to a question about an event image, each answer is rewarded by label
matching, and the group-normalized advantages update the LoRA adapter of the language
model.}}
\label{fig:method}
\end{figure}
}%
}

\label{sec:introduction}
Event cameras~\cite{gallego2020survey} capture per-pixel brightness changes asynchronously\revb{, as in event-driven sampling~\cite{adam2020multichannel,naaman2022fritem,florescu2022unlimitedte,moser2014levelcrossing},} offering high temporal resolution and dynamic range under fast motion and extreme illumination, and \revb{are} used for recognition~\revb{\cite{shi2023qisampling,orchard2015ncaltech,gehrig2019est}}, optical flow~\cite{shiba2022fast}, depth estimation~\revb{\cite{chen2024eventstereo,gehrig2021dsec}}\revb{, and image reconstruction~\cite{gu2024eventvideorecon,guo2024eventdeocclusion}}. However, understanding a scene requires more than recognizing objects: a system may need to identify an object through contextual cues, infer its state or function, or reason about spatial and temporal relations. This motivates event-conditioned reasoning, where models derive verifiable answers from \revb{events}.

Recent work has connected events with language. NeuroCLIP~\cite{guo2024neuroclip}\revb{, EventCLIP~\cite{wu2023eventclip}, and EventBind~\cite{zhou2024eventbind} apply CLIP~\cite{radford2021clip} to event data}, and EventGPT~\cite{liu2025eventgpt}, EventVL~\cite{li2025eventvl}, and EventFlash~\cite{liu2026eventflash} connect event representations with language models. \rev{EventBench~\cite{liu2025eventbench} adds counting, direction, and distance questions, Event-MLLM~\cite{zhang2026eventmllm} fuses events with RGB frames under extreme illumination, and RGBX-R1~\cite{wu2026rgbxr1} applies reinforcement learning to grounding with RGB and other modalities.} We focus on a complementary question (Fig.~\ref{fig:teaser}): how can models acquire reasoning capabilities grounded in event observations alone?

We argue that this requires valid reasoning supervision and effective optimization feedback. \rev{If a question can be answered from linguistic cues alone, a correct prediction does not indicate event-grounded understanding, and the expected answer must be verifiable.} Moreover, supervised fine-tuning (SFT) encourages a model to reproduce reference responses but does not evaluate the answers it generates, whereas reinforcement learning with verifiable rewards\revb{~\cite{guo2025deepseekr1,liu2025visualrft,shen2025vlmr1,liu2025visionreasoner,liu2025segzero,feng2025videor1}} gives direct feedback on them.

We propose EventReasoner \revb{to address} both aspects. For supervision, we build EventReasoner-24K on N-ImageNet~\cite{kim2021nimagenet}: 24,000 questions that refer to the target through its function, state, surroundings, or position, keep its category as \revb{a} verifiable answer, and can rarely be answered by a language-only model. For optimization, we adopt Group Relative Policy Optimization (GRPO)~\cite{shao2024deepseekmath} and reward sampled answers \revb{that match the labels}. \rev{We extend \revb{it} to event videos with task-specific rewards for counting, direction, and distance questions of EventMind~\cite{liu2025eventbench}.} Events are the \revb{only} visual input.

\section{EventReasoner-24K}
\label{sec:data}
N-ImageNet~\cite{kim2021nimagenet} provides event recordings of ImageNet\revb{~\cite{russakovsky2015imagenet}} images
with category labels but no question--answer pairs. We construct EventReasoner-24K, a set of
event--question--answer triplets in which the question refers to the target
object without naming it and the answer is its category label, so every answer can be
verified. \rev{It has 20,000 training and 4,000 validation questions\revb{, 20 and 4
per category from the ImageNet splits,} and is built in three
steps: question generation, language-only filtering, and validation-set quality
control. RGB images are used only during construction.}

\emph{Question generation.} To cover different levels of reasoning, we define
three tiers. A reasoning question refers to the target through what must be
inferred, such as its use, its state, or the action around it\revb{. A spatial
question uses its position or physical relation to other objects, and a
recognition question asks what is shown.} \rev{The tiers are tried in
this order, since not every image supports an inferential reference.} A vision--language model,
GLM-5.3-flash~\cite{zai_glm53flash}, writes the question from the RGB image, the category name, and
its definition\revb{. The} \rev{question may contain neither the category name, its
synonyms, or more general names, nor colors, which events do not record. A
second pass discards questions that describe invisible content or miss the
answer.} \revb{It removes 3.4\% of the training and 3.1\% of the validation questions.}

\emph{Language-only filtering.} \rev{A question that is faithful to the image
may still reveal its answer through its wording, so a correct answer says
nothing about the events.} We therefore screen every
question with a language model, DeepSeek-V4.1-Flash~\cite{deepseek_v41flash},
given only the
question and the 1,000 category names. If its first guess is the
label, the question is rewritten one tier lower (a recognition question, within
its tier) and screened again\revb{. An} image whose third draft is still guessed is
replaced by another image of its category. \revb{Of the first drafts, 35\% of the
reasoning questions and 9\% of the recognition questions are guessed. Given}
\rev{three more tries per
final question, the same model never names the label for 21,717 \revb{questions}.} \revb{Of the final questions, 81\% pass on the first draft.}

\emph{Validation-set quality control.} \revb{For a reliable evaluation, we
replace the 652 validation questions whose label disagrees with the reassessed
labels of ReaL~\cite{beyer2020real}, since such a label may not describe the
image. To find questions that do not lead to the labeled object, a
vision--language model answers each reasoning question from the RGB image
without the label. A} text-only judge flags 82 answers as inconsistent with the
label, and the 16 confirmed as faulty by manual inspection are
replaced.

\emph{Dataset statistics.} Fig.~\ref{fig:data} summarizes the result. By
final wording, 3,228 questions are reasoning, 15,104 spatial, and 5,668
recognition, with a median length of 11 words, \rev{and the two splits are
closely matched.}
The next section uses the verifiable answers for training.

\section{EventReasoner}
\label{sec:method}
Training starts on event images and is then extended to event videos with
task-specific rewards.

\subsection{Learning from Event Images}
\label{sec:method-image}
\rev{We accumulate each event recording into one image by counting the events
at every pixel, with positive events in red and negative ones in blue, and
give it to Qwen3-VL-4B~\cite{bai2025qwen3vl} in place of an RGB image
(Fig.~\ref{fig:method}). Since \revb{it} was pre-trained on RGB images, we
first apply SFT with LoRA~\cite{hu2021lora} adapters and the label as the
target, which adapts it to the event input and the answer format and gives
GRPO a policy that samples some correct answers.}

SFT maximizes the likelihood of a single reference answer and gives the model
no feedback on the answers it produces itself. GRPO~\cite{shao2024deepseekmath}
provides this feedback. \rev{For each question, the
current} policy $\pi_\theta$ samples $G$ answers
$o_1,\dots,o_G$, and each answer is compared with the label to obtain a reward
$r_i$. The advantage is the reward normalized within the group,
$A_i=(r_i-\bar r)/\sigma_r$ with the group mean $\bar r$ and standard
deviation $\sigma_r$,
\rev{so answers that score above the group mean are reinforced and the others
are suppressed.} \rev{The policy maximizes the clipped
surrogate objective\revb{~\cite{schulman2017ppo}} in Fig.~\ref{fig:method}, where $\rho_i$ is the
probability ratio of $o_i$ under the updated and the sampling policy and a
Kullback--Leibler penalty of weight $\beta$ keeps $\pi_\theta$ close to the SFT
model $\pi_{\mathrm{ref}}$.} Only a LoRA adapter in the language model is updated\revb{, and} the vision encoder
stays fixed.

Questions of all three tiers are answered by a category name, so one rule
scores every answer: \rev{$r_i=1$ if the answer, lowercased and with
punctuation replaced by spaces, equals the label or contains it as a whole
word, and $r_i=0$ otherwise. The same rule is the evaluation metric, so the
reward optimizes the reported accuracy.}

\begin{table}[t]
\centering
\caption{\revb{Accuracy (\%) on EventReasoner-24K by question tier.}}
\label{tab:main}
\setlength{\tabcolsep}{4pt}
\begin{tabular}{l|rrrr}
\toprule
Model & Reason. & Spatial & Recog. & Overall\\
\midrule
InternVL3.5-8B~\cite{wang2025internvl35} & 2.95 & 1.54 & 2.91 & 2.03\\
MiniCPM-V-4.5~\cite{yu2026minicpmv45} & 4.72 & 5.74 & 11.63 & 6.93\\
Qwen3-VL-8B~\cite{bai2025qwen3vl} & 5.50 & 4.58 & 8.72 & 5.63\\
Qwen3-VL-32B~\cite{bai2025qwen3vl} & 5.89 & 5.24 & 8.61 & 6.08\\
Qwen3.5-4B~\cite{qwen2026qwen35} & 6.88 & 6.62 & 11.41 & 7.73\\
Qwen3.5-9B~\cite{qwen2026qwen35} & 6.09 & 6.47 & 11.86 & 7.63\\
Qwen3.5-27B~\cite{qwen2026qwen35} & 7.07 & 5.51 & 9.17 & 6.53\\
Qwen3-VL-4B~\cite{bai2025qwen3vl} (base) & 4.32 & 4.43 & 8.28 & 5.28\\
\midrule
EventReasoner & \textbf{28.29} & \textbf{31.42} & \textbf{35.79} & \textbf{32.00}\\
\bottomrule
\end{tabular}
\end{table}

\begin{table}[t]
\centering
\caption{\revb{Results (\%) on EventMind.}}
\label{tab:video}
\setlength{\tabcolsep}{4pt}
\begin{tabular}{l|rrrr}
\toprule
Model & Count & Dir. & Dist. & Overall\\
\midrule
InternVL3.5-8B~\cite{wang2025internvl35} & 60.29 & 43.35 & 10.77 & 22.60\\
MiniCPM-V-4.5~\cite{yu2026minicpmv45} & 11.64 & 31.01 & 7.21 & 14.24\\
Qwen3-VL-8B~\cite{bai2025qwen3vl} & 47.40 & 39.79 & 9.46 & 20.05\\
Qwen3-VL-32B~\cite{bai2025qwen3vl} & 43.24 & 40.12 & 8.59 & 19.36\\
Qwen3.5-4B~\cite{qwen2026qwen35} & 9.98 & 41.48 & 10.47 & 19.32\\
Qwen3.5-9B~\cite{qwen2026qwen35} & 16.22 & 41.04 & 8.94 & 18.49\\
Qwen3.5-27B~\cite{qwen2026qwen35} & 10.40 & 42.17 & 11.63 & 20.31\\
Qwen3-VL-4B~\cite{bai2025qwen3vl} (base) & 47.19 & 40.48 & 7.24 & 18.77\\
\midrule
EventReasoner & \textbf{65.07} & \textbf{45.78} & \textbf{17.59} & \textbf{28.05}\\
\bottomrule
\end{tabular}
\end{table}

\subsection{Extension to Event Videos}
\label{sec:method-video}
\rev{We \revb{then apply the same optimization} to event videos,
whose answers depend on how the scene changes over time and are no longer
category names. We use the counting, direction, and distance questions of
EventMind, the training set released with EventBench~\cite{liu2025eventbench}.
Each indoor scene is divided into short event segments\revb{,} every segment is
rendered as one time-stamped frame as above, and the frames are given to the
model in temporal order. Training follows the same two stages, with GRPO on the
three tasks jointly.}

The reward has to match the type of the answer. \rev{A direction answer is one
of seven labels and receives 1 only when it matches the reference. Counting and
distance answers are numbers, for which exact matching gives 0 to most sampled
answers, and a group with equal rewards provides no advantage.} We therefore
grade a numeric answer
$\hat a$ by its ratio to the reference $a$,
\begin{equation}
r=\bigl(\min(\hat a,a)/\max(\hat a,a)\bigr)^{4}.
\end{equation}
\rev{The ratio treats over- and under-estimation alike and is positive for
every valid answer, so a group without an exact answer is still ordered by
error\revb{. The} fourth power concentrates the reward near the reference.} Unparsable answers receive \revb{a reward of} 0.

\section{Experiments}
\label{sec:experiments}

\begin{table}[t]
\centering
\caption{\revb{Training stages (\%). Video: overall score on EventMind.}}
\label{tab:ablation}
\setlength{\tabcolsep}{4pt}
\begin{tabular}{cc|rrrrr}
\toprule
SFT & RL & Reason. & Spatial & Recog. & Overall & Video\\
\midrule
 &  & 4.32 & 4.43 & 8.28 & 5.28 & 18.77\\
\checkmark &  & 15.32 & 18.56 & 22.82 & 19.10 & 23.45\\
 & \checkmark & 6.09 & 6.58 & 10.40 & 7.38 & --\\
\checkmark & \checkmark & \textbf{28.29} & \textbf{31.42} & \textbf{35.79} & \textbf{32.00} & \textbf{28.05}\\
\bottomrule
\end{tabular}
\end{table}

\begin{figure}[t]
\centering
\includegraphics[width=0.8\columnwidth]{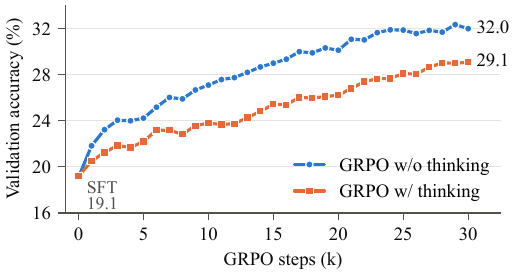}
\caption{EventReasoner-24K validation accuracy during GRPO.}
\label{fig:curve}
\end{figure}
\subsection{Setup}
\emph{Implementation.} Each N-ImageNet recording\revb{, about 50~ms long,} is rendered as
a 640$\times$480 image of 300 visual tokens. SFT trains rank-8 LoRA adapters for
three epochs and merges them. GRPO then trains a new rank-8
LoRA for 30,000 updates of four questions each\revb{, with $G=8$, a clip range of
0.2, $\beta=0.04$, a learning rate of $2\times10^{-6}$, and a temperature of 1.0}. \rev{For the videos, we split the EventMind scenes into 1,197 training scenes
\revb{with 78,118 questions} and 133 validation scenes \revb{with 9,514 questions}.} A
video scene has 32 segments of about 25~ms rendered at 288$\times$224\revb{, i.e., 1,008
visual tokens. SFT} runs for one epoch and GRPO for 7,000 updates.

\emph{Evaluation.} On the 4,000 EventReasoner-24K validation questions, we
report accuracy under the rule of the reward. On
the video validation
questions, counting and direction use exact accuracy, a distance answer is
correct when its relative error is at most 0.1, and the overall score
averages over all questions. \revb{We compare with the zero-shot models listed in
Table~\ref{tab:main} on the same event inputs, all with greedy decoding.}

\subsection{\texorpdfstring{\rev{Comparison with Zero-Shot Models}}{Comparison with Zero-Shot Models}}
\rev{\emph{Event images.} On EventReasoner-24K (Table~\ref{tab:main}), no
zero-shot model exceeds 8\% overall accuracy. Model size does not help:
Qwen3-VL gains less than one point from 4B to 32B parameters, and Qwen3.5-27B
is below its 4B version. The zero-shot models do best on recognition
questions, up to 11.86\%, and answer at most 7.07\% of the reasoning and
spatial questions. EventReasoner reaches 32.00\%, more than four times the
best zero-shot model, and leads in all three tiers.}

\rev{\emph{Event videos.} On the videos (Table~\ref{tab:video}), EventReasoner
obtains the best result on every task and raises the overall score of its base
model from 18.77\% to 28.05\%\revb{, while} the best zero-shot model, InternVL3.5-8B,
reaches 22.60\%. Zero-shot counting accuracy \revb{ranges} from 9.98\% to
60.29\%, \revb{and no zero-shot model exceeds 11.63\% on distance. EventReasoner
reaches 65.07\% and 17.59\%.}}

\begin{figure}[t]
\centering
\includegraphics[width=\columnwidth]{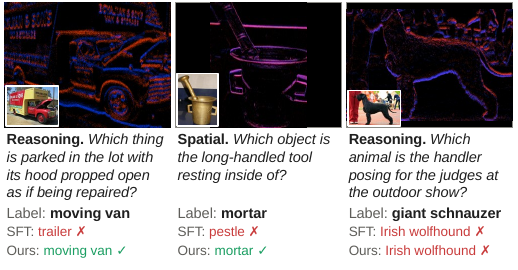}
\caption{\revb{Validation examples with the answers of the SFT model and of
EventReasoner. The RGB inset is for reference only.}}
\label{fig:examples}
\end{figure}

\subsection{\texorpdfstring{\rev{Ablation Studies}}{Ablation Studies}}
\emph{Training stages.} In Table~\ref{tab:ablation}, SFT raises the base model
from 5.28\% to 19.10\% on EventReasoner-24K and GRPO adds 12.90 points, a gain
that appears in all three tiers\rev{: GRPO corrects 570 answers that the SFT
model gets wrong and breaks 54}. Without SFT, the same 30,000 GRPO updates reach
only 7.38\%, since few
sampled answers of the base model earn a reward\rev{. On the videos, GRPO raises counting from 52.81\% to 65.07\% and distance from
12.60\% to 17.59\%, while direction changes little\revb{, from 43.42\% to 45.78\%}}.

\emph{Training length.} \rev{Fig.~\ref{fig:curve} follows the validation
accuracy during GRPO. It rises by 8.00 points within the first 10,000 updates,
grows more slowly afterwards, and levels off near 32\% after 24,000 updates. A
variant that reasons in \texttt{<thinking>} tags before answering follows the
same trend but stays 1.3 to 4.3 points lower.}

\begin{table}[t]
\centering
\caption{\revb{Reward design (\%). The first row is ours.}}
\label{tab:reward}
\setlength{\tabcolsep}{4pt}
\begin{tabular}{lr@{\hspace{12pt}}lr}
\toprule
\multicolumn{2}{c}{\revb{EventReasoner-24K}} & \multicolumn{2}{c}{\revb{EventMind}}\\
\cmidrule(r){1-2}\cmidrule(l){3-4}
Reward & Overall & Reward & Overall\\
\midrule
Label match & \textbf{27.10} & Ratio & \textbf{26.35}\\
Exact match only & 26.15 & Relative error & 25.87\\
\bottomrule
\end{tabular}
\end{table}
\emph{Reward design.} \rev{Table~\ref{tab:reward} compares rewards after}
\revb{10,000 updates on EventReasoner-24K and 1,000 updates on EventMind.}
\rev{On the event images, accepting only an exact match with the
category name lowers accuracy by about one point.} \revb{A partial reward of 0.5
for a more general name of the object is exploited: the} \rev{model
learns to enumerate generic names in ever longer answers, and its accuracy
collapses to 0\%. On the videos, a relative-error reward, which gives nothing
to answers twice the reference or larger, is below the ratio reward.}

\rev{\emph{Qualitative examples.} In the first two examples of
Fig.~\ref{fig:examples}, the SFT model names a related object (a trailer for a
moving van, the pestle for the mortar that holds it), while EventReasoner names
the label. In the third, both models answer with another large dog breed.
Fine-grained categories remain the main difficulty: on the 118 dog breeds,
accuracy rises only from 8.7\% to 12.5\%. Among the wrong answers of
EventReasoner, 65\% name another ImageNet category\revb{, against 41\% for SFT}.}

\section{Conclusion}
\label{sec:conclusion}
\revb{We presented EventReasoner-24K, whose 24,000 questions never name the
target, resist text-only guessing, and have verifiable answers, and trained
EventReasoner on it with GRPO, raising accuracy from 19.10\% after SFT to
32.00\% with gains in every question tier and on event videos. As multimodal
large models for events are still few, we will extend this reward-based
training to further event tasks and longer event streams.}

\bibliographystyle{IEEEtran}
\bibliography{references}

\end{document}